\documentclass{article}
\usepackage[T1]{fontenc}
\usepackage{iclr2027_conference,times}
\usepackage{amsmath,amssymb,booktabs,tabularx,graphicx}
\usepackage{enumitem,xcolor,xspace}
\usepackage{tikz,pgfplots}
\usetikzlibrary{arrows.meta,positioning,calc}
\usepgfplotslibrary{groupplots}
\pgfplotsset{compat=1.18}
\definecolor{gftblue}{HTML}{0072B2}
\definecolor{gftgreen}{HTML}{009E73}
\definecolor{gftorange}{HTML}{D55E00}
\definecolor{gftpink}{HTML}{B45B97}
\pgfplotsset{
 gftcurve/.style={
 width=.95\linewidth,
 tick label style={font=\scriptsize},
 label style={font=\small},
 title style={font=\small},
 grid=major,grid style={gray!15},
 mark size=1.5pt,
 unbounded coords=jump,
 legend cell align=left,
 legend style={font=\scriptsize,draw=none,legend columns=5,
 column sep=5pt,row sep=2pt,at={(.5,-.24)},anchor=north}
 }}

\usepackage{hyperref,url}
\hypersetup{colorlinks=true,citecolor=blue!55!black,linkcolor=blue!55!black,urlcolor=blue!55!black}
\newcommand{\GFT}{\textsc{GFT}\xspace}
\newcommand{\stopgrad}{\operatorname{sg}}

\newcommand{\RMS}{\operatorname{RMS}}
\title{Gradient-Guided Fine-Tuning}

\author{Dushyant Singh Chauhan and Nils Lukas
\\
Computing and Mathematical Sciences Division \\
Mohamed bin Zayed University of Artificial Intelligence
\\
Abu Dhabi, United Arab Emirates
\\
\texttt{dushyant.chauhan@mbzuai.ac.ae}, \texttt{nils.lukas@mbzuai.ac.ae}
}

\iclrfinalcopy

\begin{document}
\maketitle

\begin{abstract}
Supervised fine-tuning (SFT) trains language models to reproduce reference responses
token by token, although different reasoning trajectories can support the same
correct answer. We introduce Gradient-guided Fine-Tuning (GFT), a method for learning
from reference solutions through task-relevant activation alignment.
GFT generates a student response and replays both reference and student reasoning
through the same model. Gradients of the reference-answer negative log-likelihood
identify answer-sensitive directions, while a directional activation-alignment
objective guides parameter updates without directly optimizing full-response
cross-entropy. We combine these activation-alignment losses across all decoder layers
using normalized weights, without requiring model-specific layer selection. To mitigate
late-training generation collapse, we incorporate KL regularization on student-generated
contexts, preserving useful generation behavior while permitting representation-level
adaptation. We evaluate GFT on three mathematical reasoning benchmarks, GSM8K, MATH Intermediate
Algebra, and MATH Precalculus,
across three model sizes: \texttt{Qwen3-0.6B}, \texttt{Qwen3-1.7B}, and \texttt{Qwen3-4B}.
The best GFT configuration exceeds SFT by 0.8--3.6 percentage points on GSM8K and by
7--33 points on the two MATH subjects.
These findings support gradient-guided
activation alignment as a promising alternative to direct token imitation for
adapting reasoning models. The code is available \href{https://anonymous.4open.science/r/GFT/}{here}.
\end{abstract}

\begin{figure}[!h]
\centering
\includegraphics[width=\linewidth]{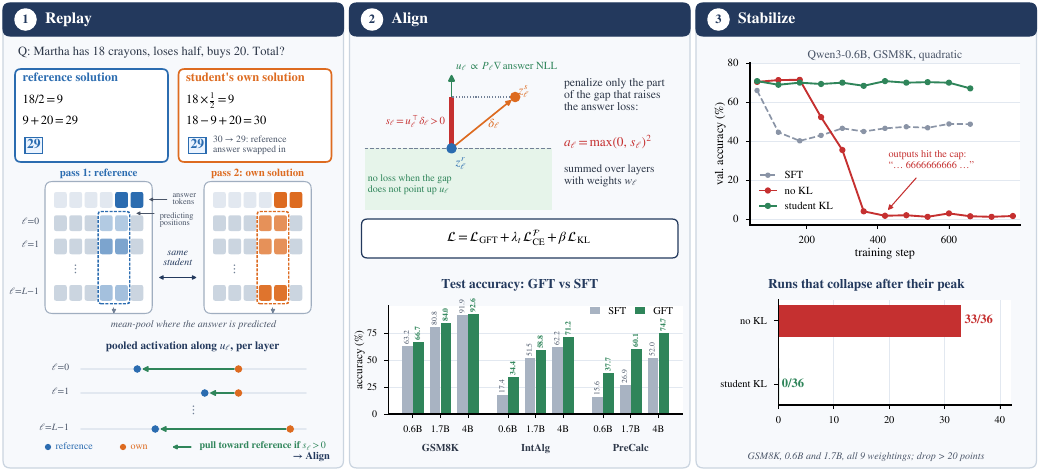}
\caption{Overview of \GFT. \textbf{(1)~Replay:} the current student replays a reference
solution and its own reasoning with the reference answer swapped in (a real GSM8K
validation example), and activations are pooled at the positions that predict the answer.
At each layer~$\ell=0,\ldots,L-1$, the arrow points from the student's coordinate along
$u_\ell$ to the reference's; its length is that layer's gap (schematic values). A layer is
pulled only when this gap raises the answer loss ($s_\ell>0$).
\textbf{(2)~Align:} only the part of the gap along the detached, filtered answer-loss
gradient $u_\ell$ that raises the answer loss is penalized.
Extraction-failure CE ($\lambda_t$, set by $\alpha$) and student KL ($\beta$)
complete the objective. \textbf{(3)~Stabilize:}
student KL to the best-validation checkpoint prevents the late collapse into repetitive,
length-capped
outputs; SFT is shown for reference. 
Bars: test accuracy (best of 12 \GFT runs) and GSM8K collapse
counts (all nine weightings) for \texttt{Qwen3-0.6B} and \texttt{Qwen3-1.7B}.}
\label{fig:teaser}
\end{figure}

\section{Introduction}
Supervised fine-tuning (SFT) on worked solutions is the standard way to adapt language
models to multi-step reasoning, whether the solutions are written by humans, filtered from
the model's own samples \citep{zelikman2022star, yuan2023scaling}, or produced by a larger
teacher \citep{ho2023reasoning, magister2023teaching}. SFT minimizes next-token
cross-entropy on the whole reference response, so it supervises the wording of the
reasoning as well as the final answer. It therefore does not distinguish between
reproducing one solution's text and developing internal computations that lead the
model's own reasoning to a correct answer.

We ask a narrower question than replacing supervision or teacher forcing:
\emph{can worked solutions guide fine-tuning through a differentiable activation
objective, without adding their full-response cross-entropy to the update?}
Matching activations is established in representation distillation, which aligns a
student's hidden states with a teacher's \citep{romero2015fitnets, sanh2019distilbert,
jiao2020tinybert}, and in representation editing, which reads, steers, or learns
interventions on hidden states \citep{zou2023repe, wu2024reft}. Raw activation distance,
however, is not a measure of reasoning quality: contextual representations are highly
anisotropic \citep{ethayarajh2019contextual}, a few rogue dimensions can dominate
similarity measures \citep{timkey2021allbark}, response length and token identity can drive the
comparison, and averaging over a whole solution can hide the localized difference that
decides the answer. A useful activation signal needs a well-defined comparison region and
a direction tied to the task.

Gradient-guided Fine-Tuning (\GFT; Figure~\ref{fig:teaser}) provides both. The current student first generates its
own solution. The reference solution and the student's reasoning, with its answer replaced
by the reference answer, are then replayed through \emph{that same student}, and
activations are pooled at the positions that predict the answer. A detached gradient of the
reference-answer negative log-likelihood (NLL) on the student replay gives an
answer-sensitive direction at each layer. After a fixed common-direction filter, \GFT
penalizes only the part of the gap to the reference activations that lies along this
direction and raises the NLL; the rest of the gap is left free.

Because this loss acts only at answer positions, two optional terms complete the
objective: cross-entropy on the reference solution for examples whose answer cannot be
extracted, and a KL term, as in KL-regularized fine-tuning \citep{ouyang2022training},
that keeps the model close to its best-validation checkpoint on its own generations.
Without the KL term, accuracy often collapses late in training into repetitive,
length-capped text, a degeneration known from greedy decoding of likelihood-trained models
\citep{holtzman2020curious, welleck2020unlikelihood}; with it, this collapse almost entirely disappears (53 of 54 runs).

Three properties distinguish this construction. It needs no teacher network: unlike
on-policy distillation \citep{agarwal2024onpolicy}, its references are dataset solutions
or teacher-written text, used without teacher logits or activations. Its reference
activations are recomputed by the current student rather than taken from a frozen model,
so the target moves with training. And it combines all decoder layers with normalized,
depth-independent weights, so no model-specific layer selection is needed.

Our contributions are:
\begin{enumerate}[leftmargin=*,noitemsep]
\item An answer-NLL-guided, one-sided activation objective that, combined with
extraction-failure cross-entropy and KL regularization, has two interpretable controls:
the activation share $\alpha$ and the KL weight $\beta$.
\item A same-student reference construction and a family of normalized all-layer weighting
rules that require no model-specific layer selection.
\item An empirical study on mathematical reasoning showing that \GFT exceeds a
protocol-matched SFT baseline in most configurations and that student KL nearly removes the
post-peak collapse of unregularized training.
\end{enumerate}

\section{Related Work}
Learning from a stronger model is usually framed as knowledge distillation. The student
matches the teacher's output distribution \citep{hinton2015distilling}, its generated
sequences \citep{kim2016sequence}, or a reverse-KL objective suited to generation
\citep{gu2024minillm}; for reasoning, small models are fine-tuned on a larger teacher's
rationales \citep{ho2023reasoning, magister2023teaching}. Other methods match internal
states instead: intermediate features \citep{romero2015fitnets}, hidden-state cosines
\citep{sanh2019distilbert}, several teacher layers \citep{sun2019patient}, attention
maps \citep{jiao2020tinybert, wang2020minilm}, or only the output-relevant part of the
teacher's feature geometry \citep{saadi2026flexkd}. Both families need a teacher, and
representation matching also needs a mapping between teacher and student layers or widths.

The teacher can also share the student's architecture or be the model itself. Born-again
networks distill a trained network into an identically parameterized student
\citep{furlanello2018born}. STaR, rejection-sampling fine-tuning, and ReST$^{\text{EM}}$ fine-tune
on self-generated reasoning that reaches the correct answer \citep{zelikman2022star,
yuan2023scaling, singh2024beyond}, and ReST trains on self-generated samples filtered by a
reward model \citep{gulcehre2023rest}; all of them learn from output tokens rather than
internal activations. Training on self-generated text also narrows the gap
between training and generation contexts \citep{bengio2015scheduled, ross2011dagger},
which on-policy distillation exploits with teacher feedback on student outputs
\citep{agarwal2024onpolicy} or representation alignment on student rollouts
\citep{yang2026oprd}.

Hidden states also carry directions that can be read and steered
\citep{zou2023repe, li2023iti} or edited through learned interventions \citep{wu2024reft}.
Contextual representations are anisotropic \citep{ethayarajh2019contextual}, a few rogue
dimensions dominate their similarity measures \citep{timkey2021allbark}, and for
static word embeddings removing the dominant common directions makes representations more
informative \citep{mu2018allbut}; this motivates our common-direction filter. Adding such objectives to fine-tuning raises
questions of balance and stability: GradNorm learns task weights from gradient magnitudes
\citep{chen2018gradnorm}, KL penalties keep a fine-tuned model close to a reference
policy \citep{ouyang2022training}, and likelihood-trained models decoded greedily are
prone to repetitive degeneration \citep{holtzman2020curious, welleck2020unlikelihood},
which we observe as late-training collapse.

\GFT sits between these lines of work. Like self-training, it needs no teacher network,
but its signal is not cross-entropy: the reference activations come from the same current
student reading the reference solution, so no cross-model layer mapping is required, and
the student's own reasoning is replayed with the reference answer swapped in. The closest
method, on-policy representation distillation \citep{yang2026oprd}, also aligns hidden
states on student rollouts, but to a teacher network's states at selected layers; \GFT
takes its targets from the student's own replay of the reference solution. Unlike
feature matching, which pulls every coordinate toward a target, and steering methods,
which rely on probed or learned directions, \GFT penalizes only the part of the activation
gap along the detached reference-answer NLL gradient, and only when closing it should
lower that loss. It spans all decoder layers with normalized weights instead of selected
layers, and anchors its KL to its own best-validation checkpoint on student-generated
contexts rather than to the initial model.

\section{Method}
\subsection{Reference and Student-Prefix Replays}
Let $x$ be a prompt, $y^{r}$ its reference worked solution, and
$p_\theta$ the current student. Generate $y^{s}$ greedily from $x$ and identify
the marked answer-content span in each solution. Form $\widetilde y^{s}$ by
replacing only the student answer content with the reference answer.
This leaves the student's preceding reasoning intact.
All quantities below are computed per training pair~$i$; we omit the index $i$ where
unambiguous.
If the student gives 17 and the reference gives 16, both answer-prediction
regions are evaluated with 16 as the target, but under different reasoning
prefixes. This avoids making answer-token identity the whole comparison.

\begin{figure}[t]
\centering
\definecolor{gftref}{HTML}{2B6CB0}\definecolor{gftself}{HTML}{DD6B20}%
\definecolor{gftgreen}{HTML}{2F855A}\definecolor{gftnavy}{HTML}{23395D}%
\definecolor{gftred}{HTML}{C53030}%
\begin{tikzpicture}[font=\footnotesize, >={Latex[length=1.7mm,width=1.3mm]},
  card/.style={draw=#1, fill=#1!6, rounded corners=3pt, line width=0.7pt, align=center,
               inner sep=3.5pt, text width=2.6cm},
  model/.style={draw=gftnavy, fill=gftnavy!7, rounded corners=3pt, line width=0.7pt,
                align=center, minimum width=1.5cm, minimum height=0.95cm},
  vec/.style={draw=#1, fill=#1!14, rounded corners=2pt, line width=0.6pt,
              minimum width=0.9cm, minimum height=0.55cm},
  op/.style={draw=#1, fill=white, rounded corners=3pt, line width=0.6pt, align=center,
             inner sep=3.5pt},
  op/.default=gray!55,
  fwd/.style={->, line width=0.6pt, draw=black!65},
  det/.style={->, line width=0.6pt, draw=black!45, dash pattern=on 2.2pt off 1.6pt},
  grad/.style={->, line width=0.9pt, draw=gftred}]

\node[card=gftref] (ref) at (0,1.65)
  {\textbf{Reference solution}\\$(x,\,y^r)$};
\node[card=gftself] (self) at (0,0)
  {\textbf{Student prefix}\\$(x,\,\tilde y^s)$\\[-1pt]{\scriptsize greedy reasoning $y^s$}\\[-2pt]{\scriptsize answer $\to$ reference}};

\node[model, dash pattern=on 2.2pt off 1.6pt] (m1) at (3.05,1.65)
  {$p_\theta$\\[-1pt]{\scriptsize no gradient}};
\node[model] (m2) at (3.05,0) {$p_\theta$\\[-1pt]{\scriptsize with gradient}};
\node[font=\scriptsize\itshape, text=gftnavy, align=center] at (3.05,0.83) {same current\\[-2pt]student};

\node[vec=gftref]  (zr) at (5.0,1.65) {$z^r_\ell$};
\node[vec=gftself] (zs) at (5.0,0)    {$z^s_\ell$};
\node[font=\scriptsize, text=black!60, align=center] at (5.0,2.3)
  {pooled at answer\\[-2pt]positions, each $\ell$};
\node[op] (nll) at (3.8,-1.3) {answer NLL $\mathcal N^s$};

\node[op=gftself] (gap) at (7.6,0.83)
  {$\delta_\ell=P_\ell\,(z^s_\ell-z^r_\ell)/c_\ell$\\[-1pt]{\scriptsize filtered, scaled gap}};
\node[op=gftgreen, dash pattern=on 2.2pt off 1.6pt] (u) at (7.6,-1.3)
  {$u_\ell=P_\ell g_\ell/\|P_\ell g_\ell\|$\\[-1pt]{\scriptsize $g_\ell$: $\partial\mathcal N^s/\partial h^s_{\ell,t}$ pooled over $A^s$, detached}};

\node[op=gftgreen, line width=0.8pt] (a) at (10.25,-0.23)
  {$a_\ell=\max(0,\,s_\ell)^2$\\[-1pt]{\scriptsize $s_\ell=u_\ell^\top \delta_\ell$, penalized only if $>0$}};
\node[op=gftnavy, fill=gftnavy!6, line width=0.8pt] (obj) at (8.55,-2.4)
  {$\mathcal L_{\mathrm{GFT}}=\frac{1}{|\mathcal V|}\sum_{i\in\mathcal V}\sum_\ell w_\ell\,a_{i,\ell}$\\[1pt]
   {\scriptsize full objective adds $\lambda_t\,\mathcal L^{\mathcal F}_{\mathrm{CE}}+\beta\,\mathcal L_{\mathrm{KL}}$
    (Eq.~\ref{eq:full})}};

\draw[det] (ref) -- (m1);
\draw[fwd] (self) -- (m2);
\draw[det] (m1) -- (zr);
\draw[fwd] (m2) -- (zs);
\draw[fwd] ([xshift=-1.5mm]m2.south east) -- ([xshift=-1.5mm]m2.south east |- nll.north);
\draw[det] (zr.east) to[out=0,in=160] (gap.north west);
\draw[fwd] (zs.east) to[out=0,in=200] (gap.south west);
\draw[det] (nll) -- (u);
\draw[fwd] (gap.east) -| (a.north);
\draw[det] (u.east) -| (a.south);
\draw[fwd] (a.east) -- ++(0.3,0) |- (obj.east);
\draw[grad] (obj.south) -- ++(0,-0.3) -| ([xshift=-5.5mm]m2.south);
\node[font=\scriptsize, text=gftred, anchor=north] at (4.3,-3.2)
  {gradient of $\mathcal L_{\mathrm{GFT}}$ reaches the LoRA parameters only through $z^s_\ell$};

\begin{scope}[shift={(-1.3,-1.25)}, font=\scriptsize]
  \draw[fwd] (0,0) -- (0.5,0); \node[anchor=west] at (0.55,0) {forward};
  \draw[det] (0,-0.3) -- (0.5,-0.3); \node[anchor=west] at (0.55,-0.3) {detached};
  \draw[grad] (0,-0.6) -- (0.5,-0.6); \node[anchor=west] at (0.55,-0.6) {gradient};
\end{scope}
\end{tikzpicture}
\caption{One \GFT training step. The reference solution and the student's own reasoning with
the reference answer swapped in are replayed through the same current student $p_\theta$;
the reference pass carries no gradient. At each layer $\ell$, activations are pooled at the
answer-prediction positions, and the filtered gap $\delta_\ell$ is projected onto the detached,
normalized gradient $u_\ell$ of the reference-answer NLL. Only a positive projection is
penalized (Eq.~\ref{eq:hinge}), and $\mathcal L_{\mathrm{GFT}}$ updates the LoRA parameters
only through $z^s_\ell$. The CE and KL terms of Eq.~\ref{eq:full} use separate forward passes
(not drawn). Validation and test use ordinary generation without this computation.}
\label{fig:workflow}
\end{figure}
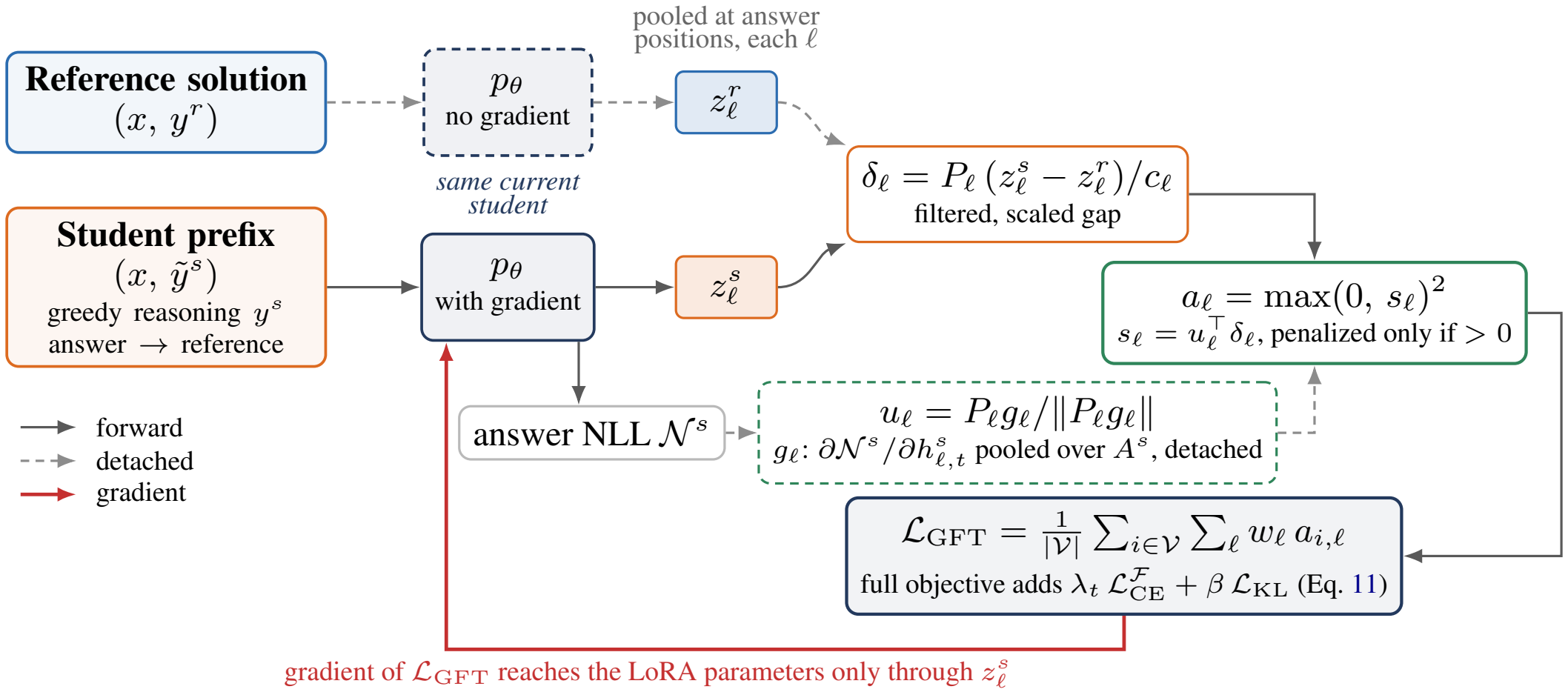

Both $(x,y^{r})$ and $(x,\widetilde y^{s})$ are causally teacher-forced through
$p_\theta$ (Figure~\ref{fig:workflow}). The reference branch runs without gradients. The self branch
retains the graph needed for the activation loss. Dropout is disabled during
both replays. Activations are captured at \emph{decoder-block outputs before
the model's final normalization}, including the last block.

For branch $k\in\{r,s\}$, let $h^k_{\ell,t}$ be the output of decoder block $\ell$ (of $L$ blocks) at
position $t$, let $A^k$ contain the positions immediately preceding answer-content target
tokens, and define
\begin{equation}
 z^k_\ell=\frac{1}{|A^k|}\sum_{t\in A^k}h^k_{\ell,t},
 \qquad \ell=0,\ldots,L-1 .
 \label{eq:pool}
\end{equation}
Different reasoning lengths do not require token-by-token alignment.
The target $z^r_\ell$ is detached but recomputed by the current student.

\subsection{Answer-Sensitive Activation Loss}
Compute mean NLL over the reference-answer target tokens in the
student-prefix replay, denoted $\mathcal N^s$.
Writing $\mathcal V$ for the valid pairs of a microbatch (those whose answer spans survive
replay), $v_i^s$ for the full prompt and answer-replaced student sequence,
and $T_i^s$ for its answer-content target positions, the masked loss is
\begin{equation}
 \mathcal N^s=-\frac{1}{\sum_{i\in\mathcal V}|T_i^s|}
 \sum_{i\in\mathcal V}\sum_{t\in T_i^s}
 \log p_\theta(v^s_{i,t}\mid v^s_{i,<t}).
 \label{eq:nll}
\end{equation}
The activation at position $t-1$ predicts the target at $t$;
the answer token is not visible to its own prediction position.
For each layer, pool its token-activation gradients at the same prediction
positions:
\begin{equation}
 g_\ell=\stopgrad\left[
 \frac{1}{|A^s|}\sum_{t\in A^s}
 \frac{\partial\mathcal N^s}{\partial h^s_{\ell,t}}
 \right].
 \label{eq:gradient}
\end{equation}
where $\stopgrad[\cdot]$ denotes stop-gradient.

A training-only calibration pass estimates the dominant common principal
direction $U_\ell$ per layer. Calibration uses pooled activations from both
branches, unit-normalized and then centered; it requests 128 training pairs and
fits on the usable pairs obtained. The basis is then frozen.
Let $P_\ell=I-U_\ell U_\ell^\top$ remove this direction.
For each pair, define
\begin{align}
 c_\ell &= \stopgrad\left[
 \max\left(\tfrac12(\|z^s_\ell\|_2+\|z^r_\ell\|_2),10^{-6}\right)
 \right], \\
 \delta_\ell &= P_\ell\frac{z^s_\ell-\stopgrad(z^r_\ell)}{c_\ell},
 \qquad
 u_\ell = \stopgrad\left[
 \frac{P_\ell g_\ell}{\|P_\ell g_\ell\|_2}
 \right], \\
 a_\ell &= [\max(0,s_\ell)]^2,
 \qquad s_\ell=u_\ell^\top \delta_\ell .
 \label{eq:hinge}
\end{align}
Numerically negligible filtered gradients are assigned $u_\ell=0$;
Appendix~\ref{sec:implementation} specifies the threshold.
The scale is detached to prevent minimizing the loss by manipulating its
denominator within the update. The activation difference and the gradient are
filtered in the same coordinate system.

A positive inner product means that the self-minus-reference displacement
projects onto the local NLL-increasing direction. The hinge encourages reducing
that positive projection; it does not keep rewarding movement after crossing
the reference projection. A nonpositive projection receives no loss.

Over the valid pairs $\mathcal V$ of a microbatch, the activation loss is
\begin{equation}
 \mathcal L_{\mathrm{GFT}}
 =\frac{1}{|\mathcal V|}\sum_{i\in\mathcal V}
   \sum_{\ell=0}^{L-1}\stopgrad(w_\ell)a_{i,\ell},
 \qquad \sum_\ell w_\ell=1 .
 \label{eq:gft}
\end{equation}
Section~\ref{sec:objective} combines $\mathcal L_{\mathrm{GFT}}$ with an optional
extraction-failure CE term and a KL regularizer.
Backpropagation through $z^s_\ell$ updates trainable student parameters.
Answer NLL supplies the direction (Eq.~\ref{eq:gradient}), so \GFT still uses
cross-entropy information.

\subsection{What the Update Encourages}
Hold the reference, direction, filter, and scale fixed within one backward
pass. With $s_\ell$ from Eq.~\eqref{eq:hinge}, the derivative of one layer's loss is
\begin{equation}
 \frac{\partial a_\ell}{\partial z^s_\ell}
 =\frac{2\max(0,s_\ell)}{c_\ell}P_\ell^\top u_\ell
 =\frac{2\max(0,s_\ell)}{c_\ell}u_\ell .
 \label{eq:update}
\end{equation}
The last equality uses an orthogonal projector and a direction in its range.
At an active pair, a local descent step on the pooled activation moves
opposite the filtered NLL gradient. Its magnitude, $2\max(0,s_\ell)/c_\ell$, depends only
on the positive reference-relative gap, not on the NLL value or its gradient norm.
At an inactive pair, this layer's term supplies zero gradient.
Consequently, \GFT is not simply answer CE with a constant coefficient:
the reference, projection, hinge, and layer aggregation change the update.

Parameter gradients multiply Eq.~\ref{eq:update} by the activation-to-parameter
Jacobian, so losses from different layers combine through shared parameters, and a
late-layer loss can also update earlier adapters. We do not backpropagate through the
discrete student generation or through the NLL-gradient calculation itself.

The loss also does not enforce equality of complete activation vectors.
For fixed $u_\ell$, every displacement with $u_\ell^\top \delta_\ell\leq0$
has zero loss, including displacements with a large component perpendicular
to $u_\ell$. This permits movement not opposed by the chosen local signal.

\subsection{Nine Layer-Weighting Options}
\label{sec:weights-def}
Use relative depth $d_\ell=(\ell+1)/L$ and its reversal
$\bar d_\ell=(L-\ell)/L$. The static rules set $w_\ell=b_\ell/\sum_jb_j$ with
\begin{equation}
 b_\ell\in\{\,1,\; d_\ell,\; d_\ell^2,\; \exp(d_\ell)-1\,\}
 \label{eq:static-weights}
\end{equation}
(uniform, linear, quadratic, and exponential), and their reversals replace $d_\ell$
by $\bar d_\ell$; reversing uniform gives uniform. Coefficients are normalized over
all $L$ layers in the primary comparison (Appendix Table~\ref{tab:weights}).

The remaining two options are adaptive. First compute the unweighted
activation loss $\mathcal L_u$ and its gradient with respect to each live
self-replay decoder output tensor $H^s_\ell$. Let
\begin{equation}
 q_\ell=\stopgrad\left[
 \RMS_{\text{nonpadding tokens, dimensions}}
 \left(\frac{\partial\mathcal L_u}{\partial H^s_\ell}\right)
 \right],\qquad
 \pi_\ell=\frac{q_\ell}{\sum_jq_j}.
\end{equation}
Adaptive weighting sets $w_\ell=\pi_\ell$; reverse-adaptive sets
$w_\ell=(1-\pi_\ell)/(L-1)$ for $L>1$, a normalized complement. All-zero strengths
fall back to uniform.

The adaptive variants use the current microbatch only, without smoothing.
The static rules give positive coefficients at every layer.

\subsection{Full Training Objective}
\label{sec:objective}
The complete objective adds two optional terms to the activation loss of
Equation~\ref{eq:gft}:
\begin{equation}
 \mathcal L(\theta)=\mathcal L_{\mathrm{GFT}}
 +\lambda_t\,\mathcal L_{\mathrm{CE}}^{\mathcal F}
 +\beta\,\mathcal L_{\mathrm{KL}} .
 \label{eq:full}
\end{equation}
Here $\lambda_t\ge0$ is a per-step CE coefficient set by the activation share
$\alpha\in(0,1]$, and $\beta\ge0$ weights the KL regularizer.
We study four settings that cross $\alpha\in\{1,0.9\}$ (without or with
extraction-failure CE) with $\beta\in\{0,0.05\}$ (without or with student KL).

\paragraph{Extraction-failure CE.}
Let $\mathcal F$ be the pairs in a batch whose student generation contains no
extractable answer span. These pairs have no answer-prediction positions, so
they contribute nothing to $\mathcal L_{\mathrm{GFT}}$.
$\mathcal L_{\mathrm{CE}}^{\mathcal F}$ is the token-level cross-entropy of the
full gold response, computed only for pairs in $\mathcal F$; all other pairs
contribute no CE.
The share $\alpha$ is a \emph{gradient share}, not a raw loss weight.
At each optimizer step, using gradients accumulated over the full group, the CE
coefficient is set to
\begin{equation}
 \lambda_t=\min\!\left(\frac{1-\alpha}{\alpha}\,
 \frac{\|\nabla_\theta\mathcal L_{\mathrm{GFT}}\|_2}
      {\|\nabla_\theta\mathcal L_{\mathrm{CE}}^{\mathcal F}\|_2},\;10^{3}\right)
 \label{eq:lambda}
\end{equation}
and treated as a constant in the update, so that
$\lambda_t\|\nabla_\theta\mathcal L_{\mathrm{CE}}^{\mathcal F}\|_2
=\tfrac{1-\alpha}{\alpha}\|\nabla_\theta\mathcal L_{\mathrm{GFT}}\|_2$ below the cap.
If $\alpha<1$ and a group has a CE gradient but no activation gradient, $\lambda_t=1$; if $\mathcal F$
is empty, the CE term vanishes. Setting $\alpha=1$ gives $\lambda_t=0$ and recovers
activation-only \GFT. With $\alpha=0.9$, CE supplies one tenth of the summed GFT and CE
gradient norms.

We use this term for three reasons. Failed extraction occurs precisely when
generation degrades, for example by repeating digits until the length cap, and
this is where the activation loss loses its signal. Restricting CE to these
pairs keeps the update dominated by activation alignment. Defining $\alpha$ as a
gradient share makes it interpretable even though the two losses differ in
scale by orders of magnitude.

\paragraph{KL regularization.}
Let $p_{\mathrm{ref}}$ be a frozen copy of the adapter. It is initialized from
the starting adapter and replaced whenever validation accuracy strictly
improves, so it is the best-validation checkpoint so far. The KL is measured on the
current student's greedy rollouts $y^s_i$, the same generations used for the activation
loss but unmodified (no answer replacement), for every pair $i$ of the microbatch
$\mathcal B$, including pairs excluded from $\mathcal L_{\mathrm{GFT}}$:
\begin{equation}
 \mathcal L_{\mathrm{KL}}=\frac{1}{\sum_{i\in\mathcal B}|T_i|}
 \sum_{i\in\mathcal B}\sum_{t\in T_i}
 \mathrm{KL}\!\left(p_{\mathrm{ref}}(\cdot\mid x_i,y^s_{i,<t})\;\big\|\;
 p_\theta(\cdot\mid x_i,y^s_{i,<t})\right),
\end{equation}
where $T_i$ contains the response positions of $y^s_i$ up to and including the first
end-of-sequence token. Student KL uses a fixed $\beta=0.05$; no KL corresponds to
$\beta=0$.

We add this term because activation-only training shows abrupt post-peak
collapse (Section~\ref{sec:collapse}). The collapse appears in the model's own
generations as runaway repetition, so the KL is measured on those contexts.
Anchoring to the best-validation checkpoint penalizes drift away from the best
behavior observed so far, while still allowing activation-level adaptation.

\subsection{Training and Inference}
A persistent vLLM worker \citep{kwon2023vllm} generates a batch using the
current LoRA snapshot before each optimizer accumulation group.
Model weights do not change within that group, so its microbatches share
the same generation snapshot. Hugging Face Trainer handles optimization,
checkpointing, and scheduling on the training GPU. When the CE or KL term is active, the
GFT, CE, and KL gradients are accumulated in separate buffers over the group and combined
with $\lambda_t$ and $\beta$ at the group boundary, before clipping and the optimizer step.

Pairs with missing answer spans, spans lost during replay truncation, or
student generations ending at the token cap are excluded from the activation
loss. Both correct and incorrect usable student responses are included.
With $\alpha<1$, pairs with a missing answer span receive the gold-response CE
term instead. With $\alpha=1$, an entirely invalid microbatch has zero activation loss;
the KL term, if enabled, still applies.
The KL term, when enabled, is computed with a frozen copy of the model on the
same raw generated responses.

Validation and test require only normal prompt-to-output generation using
vLLM. Neither activation comparison nor answer replacement is used at
inference. The test run loads the checkpoint selected by validation accuracy.
Appendix~\ref{sec:algorithm} specifies the update ordering.

\section{Experimental Setup}
\label{sec:setup}
\paragraph{Data and models.}
We use GSM8K \citep{cobbe2021gsm8k} and the Intermediate Algebra and Precalculus subjects
of MATH \citep{hendrycks2021math},\footnote{\url{https://huggingface.co/datasets/DigitalLearningGmbH/MATH-lighteval}}
with the datasets' worked solutions as training references. We hold out 10\% of each
training set for validation and report accuracy on the official test sets (1,319, 903,
and 546 problems). We fine-tune \texttt{Qwen3-0.6B}, \texttt{Qwen3-1.7B}, and \texttt{Qwen3-4B}
\citep{yang2025qwen3} with LoRA \citep{hu2022lora}; all generation uses non-thinking,
greedy decoding. Appendix Table~\ref{tab:setup} lists all data, optimization,
token-limit, objective, and hardware settings.

\paragraph{Design space.}
We first train the two smaller models on GSM8K with all nine layer weightings
(Section~\ref{sec:weights-def}) and the four objective settings
(Section~\ref{sec:objective}), giving 36 runs per model. We then carry the three
weightings that together cover the best GSM8K result of each model, uniform, linear, and
quadratic (Section~\ref{sec:setup-weights}), to the remaining experiments, giving 12 runs
per model and benchmark, each compared with an SFT baseline that minimizes cross-entropy on
the full reference solution under the same data, prompt, and training protocol (Appendix
Table~\ref{tab:setup}).

\paragraph{Selection and scoring.}
A new best checkpoint is retained only for a strict increase in validation accuracy;
ties keep the earlier checkpoint and count toward patience. Test accuracy is always
measured at the best-validation checkpoint, on the full test set. On GSM8K, a numeric
extractor reads the marked answer and otherwise falls back to the last number; on MATH,
a prediction is correct only if its final \texttt{\textbackslash boxed\{\}} answer is
equivalent to the gold answer under \texttt{math-verify}. Unparseable predictions count
as wrong.

\section{Results}

\subsection{GFT versus SFT}
Table~\ref{tab:main} summarizes the three selected weightings on all three benchmarks.
\texttt{Qwen3-4B} uses the same settings as \texttt{Qwen3-1.7B}.
On GSM8K (Appendix Table~\ref{tab:gsm8k-weightings}), 32 of the 36 \GFT runs of \texttt{Qwen3-0.6B} exceed the 63.15\% SFT baseline, one
matches it, and three fall below; the best reaches 66.72\% (+3.57 points). For
\texttt{Qwen3-1.7B}, 35 of 36 runs exceed the 80.82\% baseline and one matches it; the best
reaches 84.00\% (+3.18). For \texttt{Qwen3-4B}, whose SFT baseline is already 91.89\%, \GFT still
exceeds it in 7 of the 12 runs and matches it in one; the best reaches
92.65\% (+0.76). Figure~\ref{fig:active} (bottom) shows the same advantage during training: with
student KL, every \GFT run stays at or above SFT at every validation check.

On the MATH subjects, every \GFT run exceeds its SFT baseline.
For Intermediate Algebra the margins are 12--17 points for \texttt{Qwen3-0.6B}, 3--7 points
for \texttt{Qwen3-1.7B}, and 4--9 points for \texttt{Qwen3-4B}. For Precalculus they are 10--22 points for
\texttt{Qwen3-0.6B} and 9--23 points for \texttt{Qwen3-4B}. The Precalculus margins for \texttt{Qwen3-1.7B} are
larger still (21--33 points); part of this gap comes from SFT outputs that repeat text until
the 4,096-token cap (44\% of its test outputs), and on outputs that finish, \GFT still leads
SFT by 13--20 points (16 on average).

\begin{table}[!h]
\centering\small
\setlength{\tabcolsep}{3.4pt}
\caption{Test accuracy (\%) of SFT and \GFT on three benchmarks, for the three weightings
selected on GSM8K (Appendix~\ref{sec:gsm8k-weightings}). $\alpha$ is the activation share of the
objective ($\alpha=0.9$ adds extraction-failure CE); Student denotes student KL with $\beta=0.05$.
Each cell is one training run evaluated at its best-validation checkpoint on the full test set
(GSM8K 1{,}319; Intermediate Algebra 903; Precalculus 546). Bold marks the best \GFT cell per
model and benchmark.}
\label{tab:main}
\resizebox{\linewidth}{!}{%
\begin{tabular}{lcccccccccccc}
\toprule
& \multicolumn{4}{c}{\textbf{\texttt{Qwen3-0.6B}}} & \multicolumn{4}{c}{\textbf{\texttt{Qwen3-1.7B}}} & \multicolumn{4}{c}{\textbf{\texttt{Qwen3-4B}}} \\
\cmidrule(lr){2-5}\cmidrule(lr){6-9}\cmidrule(lr){10-13}
& \multicolumn{2}{c}{\textbf{\boldmath$\alpha=1$}} & \multicolumn{2}{c}{\textbf{\boldmath$\alpha=0.9$}} & \multicolumn{2}{c}{\textbf{\boldmath$\alpha=1$}} & \multicolumn{2}{c}{\textbf{\boldmath$\alpha=0.9$}} & \multicolumn{2}{c}{\textbf{\boldmath$\alpha=1$}} & \multicolumn{2}{c}{\textbf{\boldmath$\alpha=0.9$}} \\
\cmidrule(lr){2-3}\cmidrule(lr){4-5}\cmidrule(lr){6-7}\cmidrule(lr){8-9}\cmidrule(lr){10-11}\cmidrule(lr){12-13}
\textbf{Weighting} & \textbf{No KL} & \textbf{Student} & \textbf{No KL} & \textbf{Student} & \textbf{No KL} & \textbf{Student} & \textbf{No KL} & \textbf{Student} & \textbf{No KL} & \textbf{Student} & \textbf{No KL} & \textbf{Student} \\
\midrule
\multicolumn{13}{l}{\textbf{(a) GSM8K}} \\
SFT & \multicolumn{4}{c}{63.15} & \multicolumn{4}{c}{80.82} & \multicolumn{4}{c}{91.89} \\
Uniform & 64.90 & 64.44 & 64.90 & 64.82 & \textbf{84.00} & 82.26 & 82.26 & 82.11 & 92.57 & 91.36 & 91.66 & 92.19 \\
Linear & 64.37 & 60.35 & 66.19 & 64.22 & 83.09 & 82.79 & 83.78 & 82.03 & 92.34 & 91.66 & \textbf{92.65} & 91.51 \\
Quadratic & \textbf{66.72} & 63.38 & 65.05 & 64.97 & 83.32 & 82.41 & 83.47 & 81.80 & 92.34 & \textbf{92.65} & 92.04 & 91.89 \\
\midrule
\multicolumn{13}{l}{\textbf{(b) MATH Intermediate Algebra}} \\
SFT & \multicolumn{4}{c}{17.39} & \multicolumn{4}{c}{51.50} & \multicolumn{4}{c}{62.24} \\
Uniform & 32.89 & 32.00 & 29.79 & \textbf{34.44} & \textbf{58.80} & 55.15 & 54.82 & 56.48 & 69.32 & 70.32 & \textbf{71.21} & 69.44 \\
Linear & 30.12 & 30.56 & 30.79 & 30.23 & 57.36 & 56.59 & 57.03 & 56.26 & 69.88 & 68.66 & 69.44 & 69.55 \\
Quadratic & 31.78 & 30.45 & 31.23 & 31.56 & 56.70 & 57.03 & 55.26 & 57.48 & 70.10 & 65.89 & 69.55 & 69.88 \\
\midrule
\multicolumn{13}{l}{\textbf{(c) MATH Precalculus}} \\
SFT & \multicolumn{4}{c}{15.57} & \multicolumn{4}{c}{26.92} & \multicolumn{4}{c}{52.01} \\
Uniform & 31.68 & 36.08 & 32.60 & 35.35 & 57.69 & 57.69 & 58.97 & 58.79 & 60.81 & 73.08 & 71.25 & 73.63 \\
Linear & 25.27 & 37.36 & 30.77 & \textbf{37.73} & 56.41 & \textbf{60.07} & 58.06 & 59.71 & 73.08 & 72.53 & 70.88 & \textbf{74.73} \\
Quadratic & 31.87 & 34.43 & 31.87 & 30.95 & 47.44 & 58.06 & 57.88 & 58.42 & 69.60 & 73.44 & 69.60 & 71.98 \\
\bottomrule
\end{tabular}}
\end{table}

\subsection{How Often GFT Pulls Toward the Reference}

\begin{figure}[!h]
\centering
\includegraphics[width=\linewidth]{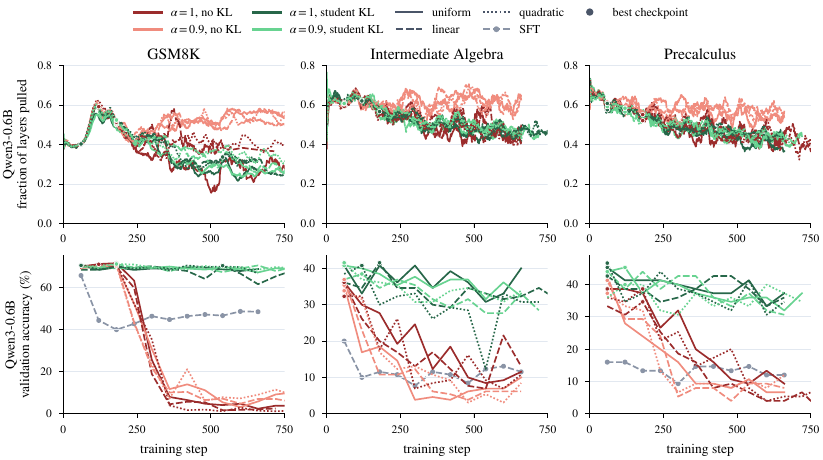}
\caption{\GFT on \texttt{Qwen3-0.6B} during the first 750 training steps. Top: fraction of
per-layer, per-example alignment terms pulled toward the reference, i.e.\ with
$u_\ell^\top \delta_\ell>0$ in Eq.~\eqref{eq:hinge} (25-step moving average). Bottom:
validation accuracy, with SFT in gray. Each panel shows the 12 runs of Table~\ref{tab:main}:
color gives the objective setting and line style the weighting; dots mark best-validation
checkpoints. Appendix Figures~\ref{fig:validation} and~\ref{fig:active-all} show all models.}
\label{fig:active}
\end{figure}

The hinge in Eq.~\eqref{eq:hinge} pulls a layer toward the reference only when
$s_\ell=u_\ell^\top \delta_\ell>0$, that is, when moving $z^s_\ell$ toward $z^r_\ell$ along the
filtered gap is predicted, to first order, to lower the NLL of the reference answer. Figure~\ref{fig:active} (top; Appendix Figure~\ref{fig:active-all} for all models) tracks the
share of per-layer, per-example terms that pass this check. Over the first 750 steps of the
72 \texttt{Qwen3-0.6B} and \texttt{Qwen3-1.7B} runs, 46\% of the terms are pulled on average (25--62\% per run), and 50\%
near the best-validation checkpoint. The check therefore excludes more than half of the
candidate alignment terms. Without it, each excluded term would move the student toward the
reference along a direction in which the local gradient predicts a higher NLL for the
reference answer. The check is also not a fixed mask. All four settings start at about
50\%; by steps 500--750 the share falls to 37\% in three settings but stays at 55\% for
$\alpha=0.9$ without KL. The three weightings follow nearly identical curves, so the pulled
share depends on the objective setting rather than on the layer weights.

\subsection{KL Regularization Prevents Post-Peak Collapse}
\label{sec:collapse}
In Table~\ref{tab:main}, student KL on average lowers best-checkpoint accuracy slightly on GSM8K (0.4--1.7
points) but raises it on Precalculus (2.7--4.6 points); its main effect appears after the peak.
Appendix Table~\ref{tab:stability} follows each run of Table~\ref{tab:main} after its best
validation check. Without KL, validation accuracy later falls by more than 20 points in 47 of
the 54 runs, on all three benchmarks and models, with drops of up to 85.4 points. The collapse
often coincides with generation reaching the output cap: in 27 of these runs, more than half of
the validation outputs are length-capped after the peak. Student KL removes these sudden
collapses: 53 of 54 runs stay within 20 points of their peak. Figure~\ref{fig:active} (bottom)
and Appendix Figure~\ref{fig:validation} show the corresponding validation curves.

Without KL, validation-based selection still recovers strong checkpoints before the
collapse; with KL, runs remain usable for the rest of training, which matters most when the stopping point is uncertain, as on
smaller or harder datasets. Because the KL reference is itself the best-validation
checkpoint, the regularizer anchors training to behavior that selection already found;
it is primarily a stabilizer.

\subsection{Layer Weightings}
\label{sec:setup-weights}
The nine weightings are close in accuracy on GSM8K
(Appendix~\ref{sec:gsm8k-weightings}): within each model, most runs lie within about
two points of each other. Ranked by mean accuracy over the four settings (Appendix
Table~\ref{tab:gsm8k-weightings}), every forward weighting of \texttt{Qwen3-1.7B}, which puts
more weight on later layers, ranks above its reversed form; for \texttt{Qwen3-0.6B} the ordering
is mixed. Quadratic ranks in the top three for both models and linear ranks first for
\texttt{Qwen3-1.7B}.

\section{Limitations}
\GFT provides a local, answer-focused training signal: it does not directly supervise the
full reasoning trace or termination, and its one-sided loss leaves activation directions
that do not affect the answer free. Each update also involves student generation, two
replays, and gradient extraction, plus a frozen-reference pass when the KL term is used, so
a step-matched comparison with SFT is not compute-matched. Our study covers one model
family up to 4B parameters on mathematical reasoning with a single training seed, and the
three weightings were selected on GSM8K and transferred unchanged to the MATH subjects and
a larger model.

\section{Conclusion}
Gradient-guided Fine-Tuning learns from reference solutions through an
answer-sensitive activation objective computed inside the student itself.
Its full objective combines this activation loss with a CE term restricted to
extraction failures and a KL regularizer anchored to the best-validation
checkpoint. \GFT exceeds a protocol-matched SFT baseline in 67 of 72 GSM8K configurations
for \texttt{Qwen3-0.6B} and \texttt{Qwen3-1.7B} and in 7 of 12 for \texttt{Qwen3-4B}, where SFT is already strong, and
every MATH run exceeds its SFT baseline. Student KL removes the post-peak collapse seen in 33
of 36 unregularized GSM8K runs, at little or no cost in best-checkpoint accuracy.

In future work, we plan to extend the objective beyond answer positions and a single
answer-sensitive direction to further activation directions, reduce its per-step overhead, and evaluate it on larger models, other domains, and additional seeds.


\section*{AI Use Statement}

Generative AI tools were used to  assist with drafting and editing the manuscript, format \LaTeX{} content, and support the design of scientific figures. All AI-assisted suggestions and outputs were reviewed by the authors for correctness, relevance, and originality. The authors take full responsibility for the final methodology, experiments, claims, and presentation.

\section*{Reproducibility Statement}
The objective, gradient stops, and layer-weighting rules are specified in
Section~3; Section~\ref{sec:setup} gives data, optimization, and selection
settings. Appendix~\ref{sec:implementation} documents extraction and
activation conventions. Code and configurations for all reported runs are available via the link in the abstract.

\section*{Ethics Statement}
This study uses publicly available models and mathematical reasoning datasets and
involves no human subjects or personal data. Its accuracy measurements do not establish
reliability for educational or other high-stakes use.

\bibliography{iclr2027_conference}
\bibliographystyle{iclr2027_conference}

\clearpage
\appendix
\section{Implementation and Reproducibility}
\label{sec:implementation}
Table~\ref{tab:setup} lists the full training, generation, and evaluation
configuration for each benchmark.

\begin{table}[!h]
\centering\footnotesize
\setlength{\tabcolsep}{4pt}
\caption{Training, generation, and evaluation configuration. A value spanning several
columns applies to all of them. Validation cadence is in optimizer steps and patience in
validation checks.}
\label{tab:setup}
\begin{tabular}{@{}llll@{}}
\toprule
\textbf{Setting} & \textbf{GSM8K} & \textbf{Intermediate Algebra} & \textbf{Precalculus} \\
\midrule
\multicolumn{4}{@{}l}{\textbf{Data}} \\
Source & GSM8K & \multicolumn{2}{l}{MATH (MATH-lighteval)} \\
Train / validation / test & 6,725 / 748 / 1,319 & 1,165 / 130 / 903 & 671 / 75 / 546 \\
Training references & \multicolumn{3}{l}{dataset worked solutions} \\
Split seed / training seed & \multicolumn{3}{l}{42 / 1333} \\
\midrule
\multicolumn{4}{@{}l}{\textbf{Models and LoRA}} \\
Students & \multicolumn{3}{l}{\texttt{Qwen3-0.6B} / \texttt{Qwen3-1.7B} / \texttt{Qwen3-4B}} \\
Decoder blocks & \multicolumn{3}{l}{28 / 28 / 36} \\
Precision & \multicolumn{3}{l}{BF16} \\
LoRA rank / \texttt{lora\_alpha} / dropout & \multicolumn{3}{l}{16 / 32 / 0.15} \\
LoRA modules & \multicolumn{3}{l}{query, key, value, output, gate, up, and down projections} \\
\midrule
\multicolumn{4}{@{}l}{\textbf{Optimization}} \\
Optimizer & \multicolumn{3}{l}{AdamW, learning rate $2\times10^{-5}$, weight decay 0.01} \\
Schedule / gradient clipping & \multicolumn{3}{l}{linear with 3\% warmup / norm 1.0} \\
Maximum epochs & 50 & 25 & 25 \\
Effective batch & 32 & 8 & 8 \\
Steps per epoch & 211 & 146 & 84 \\
Other & \multicolumn{3}{l}{dynamic padding, gradient checkpointing} \\
\midrule
\multicolumn{4}{@{}l}{\textbf{Validation and selection}} \\
Validation every / patience & \multicolumn{3}{l}{60 steps / 10 checks} \\
Best checkpoint & \multicolumn{3}{l}{strict increase in validation accuracy} \\
\midrule
\multicolumn{4}{@{}l}{\textbf{Token caps}} \\
CE input & 768 & 2,816 & 2,816 \\
Prompt & 320 & 1,024 & 1,024 \\
Generated tokens & 1,024 & 4,096 & 4,096 \\
Activation replay & 1,536 & 5,120 & 5,120 \\
vLLM context & 1,536 & 5,120 & 5,120 \\
\midrule
\multicolumn{4}{@{}l}{\textbf{\GFT objective}} \\
Layers & \multicolumn{3}{l}{all decoder blocks, before the final normalization} \\
Pooling & \multicolumn{3}{l}{answer-prediction positions} \\
Common-direction filter & \multicolumn{3}{l}{top-1 direction, 128 calibration pairs, frozen} \\
Activation share $\alpha$ / CE cap & \multicolumn{3}{l}{$\{1, 0.9\}$ / $\lambda_t\le10^3$} \\
KL weight $\beta$ / reference & \multicolumn{3}{l}{$\{0, 0.05\}$ / best-validation checkpoint, student context} \\
Answer span & last boxed numeric answer & \multicolumn{2}{l}{content of the final box} \\
\midrule
\multicolumn{4}{@{}l}{\textbf{Decoding and scoring}} \\
Decoding & \multicolumn{3}{l}{non-thinking, greedy (temperature 0), batch size 8} \\
Scoring & numeric match & \multicolumn{2}{l}{\texttt{math-verify} on the final box} \\
\midrule
Hardware & \multicolumn{3}{l}{NVIDIA A100 (80\,GB) and H200 (141\,GB) GPUs} \\
\bottomrule
\end{tabular}
\end{table}

\paragraph{Activation conventions.}
Layer numbering in the implementation is zero-based.
For a 28-block model, the last block is 27, and its output is also taken
before the model-level final normalization. Reference activations, the common-direction
basis, gradient directions, scale factors, and layer weights are detached.
Only the self activation branch provides the gradient of the GFT loss.

The filtered gradient is usable only when
$\|P_\ell g_\ell\|_2 >
10^{-6}\max(\|g_\ell\|_2,10^{-12})$.
Its norm denominator is clamped at $10^{-12}$.
The scale denominator is clamped at $10^{-6}$.

\paragraph{Answer spans and scoring are different operations.}
In the reported \GFT runs, the activation span locator uses the last marked
answer requested by the prompt: on GSM8K, the numeric prefix of the last
\texttt{\textbackslash boxed\{\}} content, with a fallback to GSM8K's \texttt{\#\#\#\#}
answer marker; on MATH,
the content of the final box. It does not use an
arbitrary reasoning number when a marked span is missing; such pairs form the
extraction-failure set $\mathcal F$ of Section~\ref{sec:objective}.
The GSM8K validation/test scorer instead first looks for a boxed and then a
\texttt{\#\#\#\#}-marked answer after text that repeats the opening words of the question;
otherwise it takes the most frequent of the last 20 boxed answers, then the most frequent
of the last 20 \texttt{\#\#\#\#}-marked answers, and finally the last number in the output.
Numeric equality is used for integer GSM8K answers.

\paragraph{Prompt.}
The \GFT runs use the same system message for training and evaluation:
\begin{quote}
You are a mathematics expert. Solve the problem step by step, showing
clear reasoning, and put your final answer in \texttt{\textbackslash boxed\{...\}}.
\end{quote}
The SFT baselines use the same message.
The model's chat template is applied with thinking disabled.
Only the question and system context are available during free generation.

\paragraph{Update boundaries.}
Student responses are generated for an optimizer accumulation group and
split into its microbatches. Each microbatch computes its valid-pair mean;
gradients are accumulated over the group, including the final partial group, in
separate GFT, CE, and KL buffers when those terms are active.
This is not a global valid-pair-weighted reduction across the entire
accumulation group. Adaptive layer weights are measured separately for each
microbatch before applying those weights.

\section{Update Algorithm and Design Rationale}
\label{sec:algorithm}
\paragraph{Initialization.}
Initialize the student and trainable LoRA adapters, the optimizer and
scheduler, and a persistent generation worker. Before optimization, fit
the common-direction basis using only usable training calibration pairs.
The saved checkpoint state keeps this basis fixed across checkpoint resume.
No validation or test activation is used to calibrate the GFT loss.

\begin{enumerate}[leftmargin=*,itemsep=3pt]
\item Take the next optimizer accumulation group of training examples.
Synchronize the current adapter snapshot to the vLLM worker and greedily
generate the group's student responses in a batch.
\item Partition the group into training microbatches. The model weights
remain unchanged until this accumulation group is complete.
\item Locate reference and student answer spans. Construct the
student-prefix/reference-answer sequence and check that both answer spans
survive tokenization and replay limits. Exclude unusable pairs.
\item Replay the reference branch without gradients and the self branch
with gradients. Disable dropout in both. Capture all decoder-block
outputs before final normalization and pool prediction-region activations.
\item Evaluate answer NLL on the self branch. Extract its activation
gradients with the graph retained for the subsequent activation-loss backward
pass, then detach those gradients. Do not accumulate this NLL directly
into parameter gradients as a training objective.
\item Form the filtered, scaled gap and the normalized filtered
direction. Compute the squared positive projection at every layer.
\item For a static weighting rule, normalize its depth coefficients.
For an adaptive rule, first measure the gradients of the unweighted activation loss
with respect to live decoder outputs; detach and normalize their strengths.
\item Reduce the weighted activation loss over usable pairs. With $\alpha<1$,
add the gold-response CE of extraction-failure pairs, rescaled to its gradient
share (Eq.~\ref{eq:lambda}). If KL is enabled, add $\beta$ times the KL to the frozen
best-validation reference on the raw student-generated contexts.
Accumulate each term's gradient over the group and combine them at the group boundary.
\item At the group boundary, clip accumulated gradients and perform the
optimizer and scheduler step.
\item At scheduled validation steps, synchronize the current adapter and
generate normally. Save a new best checkpoint only for a strict accuracy
increase and, if KL is enabled, replace the KL reference $p_{\mathrm{ref}}$ with it. After stopping, test that best checkpoint with normal generation.
\end{enumerate}

\paragraph{Why two teacher-forced passes do not remove generation.}
A known sequence can be processed in one causally masked forward pass,
with a distinct activation at each prediction position. However, a prompt
alone does not specify the student's future output tokens. Generating
those tokens still requires autoregressive decoding. Replaying the gold
sequence twice through the same deterministic current model would produce
the same activations, not the student's own reasoning trajectory.
The generation worker accelerates this necessary decoding stage; it does
not replace the replay or supply the training gradient.

\paragraph{Why answer replacement is needed.}
Comparing a state conditioned on a gold answer of 16 with one conditioned
on a student answer of 17 can largely measure token identity.
Our replacement evaluates the probability of 16 after the student's own
reasoning and compares its prediction-region states with the reference
reasoning's states. This does not claim that the student's reasoning was
correct, and subsequent answer tokens are still teacher-forced. The
construction controls the target content, not every difference between
the two contexts.

\paragraph{Why a moving reference is not a second trained teacher.}
The reference output text is fixed for a training example, but its
activation is evaluated using the current student's weights. Detaching
that branch stops its contribution to the current derivative; it does
not freeze its value for future updates. In the LoRA runs, the reference
forward uses the active adapters just as the self forward does. Only the
adapters are optimized, but their effect propagates through subsequent
attention and MLP computations.

\paragraph{Why loss scale alone is insufficient.}
A scalar loss value and its parameter-gradient norm are different
quantities. A small projected loss can produce a meaningful update;
an exactly zero loss can instead mean inactive projections or missing
valid pairs. This is why $\alpha$ in Eq.~\eqref{eq:lambda} balances gradient
norms rather than loss values. Layer weights sum to one; they are neither
CE/activation mixing fractions nor learned guarantees of equal optimization
influence.

\section{Validation Trajectories}
\label{sec:validation-curves}
\begin{figure}[!h]
\centering
\includegraphics[width=\linewidth]{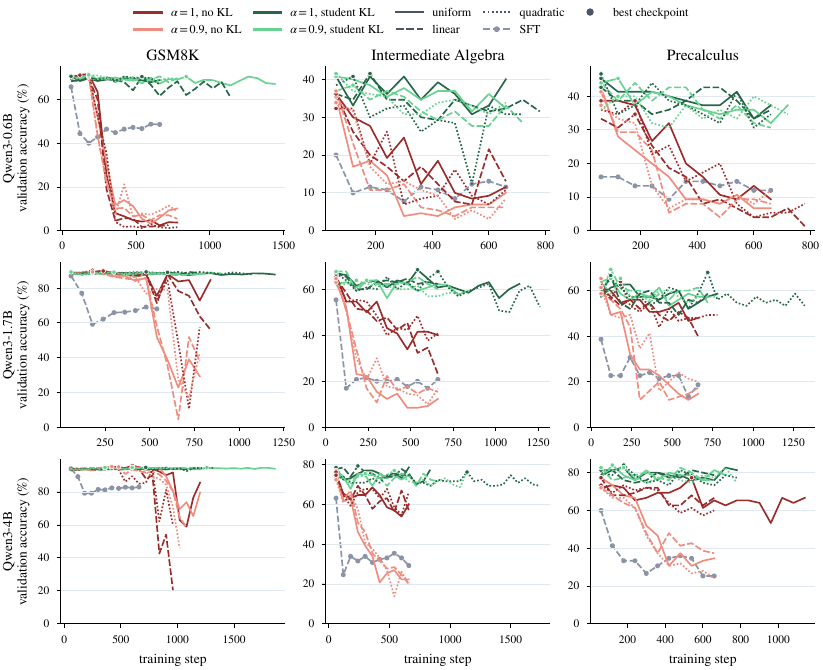}
\caption{Validation accuracy during training. Each panel shows the 12 runs of
Table~\ref{tab:main}: color gives the objective setting and line style the weighting; dots
mark best-validation checkpoints. Gray dashed lines show SFT.}
\label{fig:validation}
\end{figure}

Figure~\ref{fig:validation} shows validation accuracy during training for the 108 runs of
Table~\ref{tab:main}.

\section{Answer-Sensitivity Check Across All Models}
\label{sec:active-all}
\begin{figure}[!h]
\centering
\includegraphics[width=\linewidth]{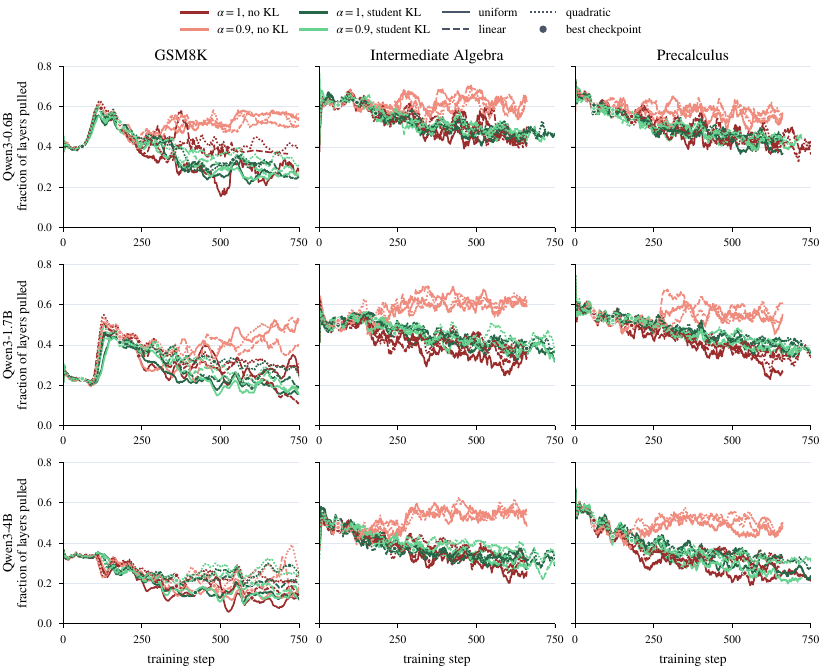}
\caption{Fraction of per-layer, per-example alignment terms pulled toward the reference,
as in Figure~\ref{fig:active}, for all three models (25-step moving average, first 750
steps). Three best checkpoints (steps 840--1260) lie beyond the plotted range.}
\label{fig:active-all}
\end{figure}

Figure~\ref{fig:active-all} extends Figure~\ref{fig:active} to all 108 runs of
Table~\ref{tab:main}, including \texttt{Qwen3-4B}.

\section{GSM8K Layer-Weighting Study}
\label{sec:gsm8k-weightings}
Table~\ref{tab:weights} lists the nine weighting rules of
Section~\ref{sec:weights-def}. Table~\ref{tab:gsm8k-weightings} reports all nine weightings on GSM8K for the four
objective settings. It is the basis for selecting the three weightings of
Table~\ref{tab:main}. Averaged over the nine weightings, settings without KL obtain the highest
best-checkpoint accuracy: 65.16\% ($\alpha=1$) and 64.32\% ($\alpha=0.9$) for \texttt{Qwen3-0.6B},
and 82.71\% and 82.65\% for \texttt{Qwen3-1.7B}; student KL lowers these averages by 0.2 to 1.7 points. We also evaluated a dual-context KL, which additionally applies
the KL on the gold response; it gave the same stability as student KL with similar
accuracy and additional cost, so we use student KL throughout.
Table~\ref{tab:stability} reports the post-peak validation behavior of the runs of
Table~\ref{tab:main} (Section~\ref{sec:collapse}).

\begin{table}[t]
\centering\small
\caption{The nine layer-weighting rules. Static rules set $w_\ell=b_\ell/\sum_jb_j$ with
relative depth $d_\ell=(\ell+1)/L$ and its reversal $\bar d_\ell=(L-\ell)/L$; reversing
uniform gives uniform. Adaptive rules use the normalized gradient strengths $\pi_\ell$ of
Section~\ref{sec:weights-def}.}
\label{tab:weights}
\begin{tabular}{lll}
\toprule
\textbf{Rule} & \textbf{Type} & \textbf{\boldmath Weight $w_\ell$} \\
\midrule
Uniform & static & $b_\ell=1$ \\
Linear & static & $b_\ell=d_\ell$ \\
Quadratic & static & $b_\ell=d_\ell^2$ \\
Exponential & static & $b_\ell=\exp(d_\ell)-1$ \\
Reverse linear & static & $b_\ell=\bar d_\ell$ \\
Reverse quadratic & static & $b_\ell=\bar d_\ell^2$ \\
Reverse exponential & static & $b_\ell=\exp(\bar d_\ell)-1$ \\
Adaptive & adaptive & $w_\ell=\pi_\ell$ \\
Reverse adaptive & adaptive & $w_\ell=(1-\pi_\ell)/(L-1)$ \\
\bottomrule
\end{tabular}
\end{table}

\begin{table}[t]
\centering\small
\setlength{\tabcolsep}{3pt}
\caption{GSM8K test accuracy (\%) for all nine layer weightings and the four objective settings.
Columns as in Table~\ref{tab:main}. Bold marks the best cell per model; Mean averages each row over the four settings.
Q3 denotes Qwen3.}
\label{tab:gsm8k-weightings}
\begin{tabular}{lcccccccccc}
\toprule
& \multicolumn{5}{c}{\textbf{\texttt{Q3-0.6B}}} & \multicolumn{5}{c}{\textbf{\texttt{Q3-1.7B}}} \\
\cmidrule(lr){2-6}\cmidrule(lr){7-11}
& \multicolumn{2}{c}{\textbf{\boldmath$\alpha=1$}} & \multicolumn{2}{c}{\textbf{\boldmath$\alpha=0.9$}} & & \multicolumn{2}{c}{\textbf{\boldmath$\alpha=1$}} & \multicolumn{2}{c}{\textbf{\boldmath$\alpha=0.9$}} & \\
\cmidrule(lr){2-3}\cmidrule(lr){4-5}\cmidrule(lr){7-8}\cmidrule(lr){9-10}
\textbf{Weighting} & \textbf{No KL} & \textbf{Student} & \textbf{No KL} & \textbf{Student} & \textbf{Mean} & \textbf{No KL} & \textbf{Student} & \textbf{No KL} & \textbf{Student} & \textbf{Mean} \\
\midrule
SFT & \multicolumn{5}{c}{63.15} & \multicolumn{5}{c}{80.82} \\
Uniform & 64.90 & 64.44 & 64.90 & 64.82 & 64.76 & \textbf{84.00} & 82.26 & 82.26 & 82.11 & 82.66 \\
Linear & 64.37 & 60.35 & 66.19 & 64.22 & 63.78 & 83.09 & 82.79 & 83.78 & 82.03 & 82.92 \\
Quadratic & \textbf{66.72} & 63.38 & 65.05 & 64.97 & 65.03 & 83.32 & 82.41 & 83.47 & 81.80 & 82.75 \\
Exponential & 64.37 & 64.29 & 64.22 & 63.53 & 64.10 & 83.24 & 83.17 & 83.17 & 81.73 & 82.83 \\
Adaptive & 63.53 & 63.00 & 63.76 & 63.61 & 63.48 & 82.49 & 82.18 & 82.03 & 82.87 & 82.39 \\
Rev.\ linear & 65.28 & 63.61 & 62.47 & 64.06 & 63.86 & 83.78 & 80.89 & 82.41 & 81.58 & 82.16 \\
Rev.\ quadratic & 65.05 & 63.53 & 63.68 & 63.53 & 63.95 & 81.65 & 82.11 & 82.79 & 82.26 & 82.20 \\
Rev.\ exponential & 65.50 & 64.82 & 64.06 & 63.15 & 64.39 & 82.03 & 82.03 & 81.50 & 82.49 & 82.01 \\
Rev.\ adaptive & \textbf{66.72} & 64.14 & 64.52 & 64.82 & 65.05 & 80.82 & 82.49 & 82.41 & 82.18 & 81.97 \\
\addlinespace[1pt]
\emph{Mean} & 65.16 & 63.51 & 64.32 & 64.08 & 64.27 & 82.71 & 82.26 & 82.65 & 82.12 & 82.43 \\
\bottomrule
\end{tabular}
\end{table}

\begin{table}[t]
\centering\small
\setlength{\tabcolsep}{3.4pt}
\caption{Post-peak validation behavior of the runs of Table~\ref{tab:main}. Each cell is the
largest drop in validation accuracy after the run's best validation check (best minus lowest
later accuracy, in points). Bold marks a collapse (drop above 20 points); $^\dagger$ marks runs
with more than half of the validation outputs hitting the generation cap after the peak. Q3 denotes Qwen3.}
\label{tab:stability}
\resizebox{\linewidth}{!}{%
\begin{tabular}{lcccccccccccc}
\toprule
& \multicolumn{4}{c}{\textbf{\texttt{Q3-0.6B}}} & \multicolumn{4}{c}{\textbf{\texttt{Q3-1.7B}}} & \multicolumn{4}{c}{\textbf{\texttt{Q3-4B}}} \\
\cmidrule(lr){2-5}\cmidrule(lr){6-9}\cmidrule(lr){10-13}
& \multicolumn{2}{c}{\textbf{\boldmath$\alpha=1$}} & \multicolumn{2}{c}{\textbf{\boldmath$\alpha=0.9$}} & \multicolumn{2}{c}{\textbf{\boldmath$\alpha=1$}} & \multicolumn{2}{c}{\textbf{\boldmath$\alpha=0.9$}} & \multicolumn{2}{c}{\textbf{\boldmath$\alpha=1$}} & \multicolumn{2}{c}{\textbf{\boldmath$\alpha=0.9$}} \\
\cmidrule(lr){2-3}\cmidrule(lr){4-5}\cmidrule(lr){6-7}\cmidrule(lr){8-9}\cmidrule(lr){10-11}\cmidrule(lr){12-13}
\textbf{Weighting} & \textbf{No KL} & \textbf{Student} & \textbf{No KL} & \textbf{Student} & \textbf{No KL} & \textbf{Student} & \textbf{No KL} & \textbf{Student} & \textbf{No KL} & \textbf{Student} & \textbf{No KL} & \textbf{Student} \\
\midrule
\multicolumn{13}{l}{\textbf{(a) GSM8K}} \\
Uniform & \textbf{69.4}$^\dagger$ & 2.8 & \textbf{67.1}$^\dagger$ & 4.0 & 17.2 & 1.6 & \textbf{66.4}$^\dagger$ & 1.9 & \textbf{37.0} & 0.8 & \textbf{29.7} & 0.8 \\
Linear & \textbf{69.5}$^\dagger$ & 9.5 & \textbf{66.4}$^\dagger$ & 3.9 & \textbf{33.7}$^\dagger$ & 1.9 & \textbf{85.4}$^\dagger$ & 1.7 & \textbf{74.3}$^\dagger$ & 1.5 & \textbf{36.8} & 0.7 \\
Quadratic & \textbf{70.2}$^\dagger$ & 3.7 & \textbf{64.7}$^\dagger$ & 2.7 & \textbf{79.7}$^\dagger$ & 1.5 & \textbf{72.1}$^\dagger$ & 1.7 & \textbf{34.8} & 2.3 & \textbf{49.6} & 0.8 \\
\midrule
\multicolumn{13}{l}{\textbf{(b) MATH Intermediate Algebra}} \\
Uniform & \textbf{27.7}$^\dagger$ & 10.0 & \textbf{31.5} & 9.2 & \textbf{32.3}$^\dagger$ & 12.3 & \textbf{54.6}$^\dagger$ & 7.7 & \textbf{20.8} & 6.2 & \textbf{55.4} & 9.2 \\
Linear & \textbf{29.2}$^\dagger$ & 12.3 & \textbf{33.1}$^\dagger$ & 10.8 & \textbf{41.5}$^\dagger$ & 6.9 & \textbf{53.9}$^\dagger$ & 8.5 & 20.0 & 9.2 & \textbf{53.9} & 6.2 \\
Quadratic & \textbf{25.4}$^\dagger$ & \textbf{28.5}$^\dagger$ & \textbf{30.8}$^\dagger$ & 10.8 & \textbf{27.7}$^\dagger$ & 17.7 & \textbf{54.6}$^\dagger$ & 6.9 & 20.0 & 6.9 & \textbf{58.5} & 8.5 \\
\midrule
\multicolumn{13}{l}{\textbf{(c) MATH Precalculus}} \\
Uniform & \textbf{29.3}$^\dagger$ & 12.0 & \textbf{36.0} & 13.3 & 14.7 & 10.7 & \textbf{53.3} & 12.0 & \textbf{24.0} & 6.7 & \textbf{46.7} & 8.0 \\
Linear & \textbf{33.3}$^\dagger$ & 9.3 & \textbf{37.3}$^\dagger$ & 13.3 & \textbf{21.3} & 17.3 & \textbf{46.7} & 14.7 & 14.7 & 6.7 & \textbf{34.7} & 6.7 \\
Quadratic & \textbf{34.7}$^\dagger$ & 16.0 & \textbf{30.7} & 9.3 & 20.0 & 14.7 & \textbf{45.3} & 10.7 & 16.0 & 10.7 & \textbf{48.0} & 8.0 \\
\bottomrule
\end{tabular}}
\end{table}

\end{document}